\documentclass[letterpaper]{article} % DO NOT CHANGE THIS
\usepackage{aaai2027}  % DO NOT CHANGE THIS
\usepackage{pdfpages}
\usepackage[hyphens]{url}  % DO NOT CHANGE THIS
\usepackage{graphicx} % DO NOT CHANGE THIS
\usepackage{natbib}  % DO NOT CHANGE THIS AND DO NOT ADD ANY OPTIONS TO IT
\usepackage{caption} % DO NOT CHANGE THIS AND DO NOT ADD ANY OPTIONS TO IT
\usepackage{amsmath}
\usepackage{amssymb}
\usepackage{booktabs}
\title{Auditing Prosodic Faithfulness in Audio-LLM Speech Emotion Explanations}
\author{
    Hyunjung Byun,
    Gun Il Kim,
    Beakcheol Jang\corresponding
}
\affiliations{
    Graduate School of Information, Yonsei University, Seoul, Republic of Korea\\
    hjbyun25@yonsei.ac.kr, kim\_gunil\_94@yonsei.ac.kr, bjang@yonsei.ac.kr
}
\begin{document}
\maketitle
\begin{abstract}
Audio Large Language Models (Audio-LLMs) increasingly explain their
speech-emotion predictions by citing vocal delivery such as tone or pitch. A
fluent prosodic rationale, however, does not guarantee that prosody drove the
prediction. We find that, in the models we audit, hearing emotional delivery,
responding when its pitch and energy are flattened, and reporting it are
different things. Our matched audit compares text-only input, original audio,
prosody-preserving resynthesis, and pitch- and energy-flattened resynthesis,
with controls for resynthesis artifacts and label order. First, apparent
reliance depends on these controls. Without them, all five main-audit models measured on CREMA-D appear to rely on
pitch and energy. With them, only Kimi-Audio shows
a reliable effect on both IEMOCAP and CREMA-D. Second, recognizing emotion in
the voice does not imply responding to its pitch and energy. The Qwen models
reach $0.78$--$0.92$ same-text accuracy on RAVDESS yet barely respond to
flattening. Third, explanations and measured sensitivity diverge in both
directions. On $32$--$47\%$ of utterances, the Qwen models cite vocal delivery where
flattening barely changes their answer, while Kimi-Audio responds to
flattening yet cites the voice in $3\%$ of its explanations. Qwen2-Audio even
cites intonation for audio whose pitch is flat. Across models,
including three newer ones, citing the voice does not track the effect of
flattening. These findings concern sensitivity to a pitch-and-energy
intervention, not every prosodic cue. Explanations are claims to verify against
matched interventions, not a record of the cues a model used.
\end{abstract}
\begin{links}
    \link{Code and supplementary material}{https://github.com/hjbyun25/prosodic-faithfulness-audit}
\end{links}
\section{Introduction}
Speech emotion depends not only on what is said but on how it is said: pitch, intensity, rhythm, pauses, laughter, and voice quality
\cite{scherer2003vocal,banse1996acoustic,elayadi2011survey}, and language models
can be induced to perceive these paralinguistic aspects
\cite{kang2025frozen}. Audio Large Language Models (Audio-LLMs) are now prompted
not just to classify spoken emotion but to explain it, often attributing a
judgment to a ``forceful tone'' or ``laughter''
\cite{wang2026emotionthinker,zhao2025c2ser}. Yet fluent
explanations need not be faithful ones
\cite{jacovi2020towards,turpin2023language}. Audio-LLMs may instead lean on lexical content. LISTEN finds
they can ``transcribe'' rather than ``listen'' \cite{chen2025listen}, and work on
emotionally incongruent speech finds semantics can dominate vocal expressiveness
\cite{correa2025emis}. A separate line of work on language models asks whether a model's
natural-language explanation reflects what actually drove its prediction
\cite{jacovi2020towards,atanasova2023faithfulness,deyoung2020eraser,
turpin2023language,lanham2023measuring,parcalabescu2023measuring}. Recent work has begun to examine
explanation faithfulness in audio models, where chain-of-thought can track the
final answer without being grounded in the audio
\cite{mousavi2025investigating}. These
questions remain unconnected for speech emotion. When a model explains an
emotion using prosody, does that explanation match how the model responds
when that prosody is removed?
We answer this with a matched signal-level audit of prosodic faithfulness. We
separate three levels of evidence: acoustic sensitivity (detecting
emotional delivery under lexical control), counterfactual prosody reliance
(whether changing prosody changes the emotion distribution under matched
intervention), and explanation attribution (whether the stated rationale
names the cue whose removal changes the answer). For each utterance we build four matched conditions: the transcript as text
only ($T$), the original audio ($A$), a prosody-preserving resynthesis ($R$),
and a pitch- and energy-flattened resynthesis ($F$). Because $R$ and $F$ share
one resynthesis path, the $R$--$F$ contrast estimates the flattening effect,
while the $A$--$R$ contrast estimates sensitivity to vocoder artifacts. Prior behavioral tests of Audio-LLM explanations perturb text-form acoustic
descriptors or the reasoning chain, and waveform perturbation has been used to
explain speech classifiers \cite{pastor2024explaining}. Our audit adds a matched
resynthesis control to a waveform intervention and links the measured effect to
the model's stated cue for each utterance. We measure reliance and attribution on
lexically unconstrained conversational speech from IEMOCAP \cite{busso2008iemocap}, and sensitivity on the
lexically controlled RAVDESS and CREMA-D corpora
\cite{livingstone2018ravdess,cao2014cremad}.
Our contributions are threefold:
\begin{itemize}
\item We introduce the T/A/R/F audit, which separates lexical evidence from
sensitivity to pitch-and-energy flattening and controls for resynthesis
artifacts and label-order instability in Audio-LLM emotion judgments.
\item We define use--explain gap measures that compare what a model measurably
relies on with what its explanation says it relied on (formalized in Method).
\item We show that the three levels dissociate in the audited models. Explanations fail
in both directions, using pitch and energy without saying so, or citing vocal
delivery where the measured effect is weak.
\end{itemize}
\section{Related Work}
\paragraph{Audio-LLMs and speech emotion understanding.}
Recent Audio-LLMs extend instruction-following language models to speech and
general audio inputs
\cite{chu2024qwen2audio,xu2025qwen25omni,tang2023salmonn,hu2024wavllm,
microsoft2025phi4mini,kimiteam2025kimiaudio}. Emotion in speech is carried by
pitch, energy, speaking rate, pauses, and voice quality
\cite{scherer2003vocal,banse1996acoustic,elayadi2011survey,poria2019emotion},
and even frozen LLM backbones can be interfaced to perceive such paralinguistic
attributes \cite{kang2025frozen}. A parallel line trains these models to reason
about and explain their emotion judgments
\cite{xu2024secap,wang2026emotionthinker,zhao2025c2ser}. That line optimizes
explanations. We audit them instead. Work on
emotionally incongruent speech shows that semantic content can dominate vocal
expressiveness \cite{correa2025emis}. Most relevant here is LISTEN
\cite{chen2025listen}. It constructs test conditions that separate lexical from
acoustic emotion cues and measures which cue drives the prediction. It finds
that models often rely on transcript-like content rather than the sound.
LISTEN audits predictions only, and does not ask what the model's explanation
claims. Our audit adds this explanation level and ties it to a signal-level
intervention.
\paragraph{Faithfulness of natural-language explanations.}
A large body of work on text language models asks whether a generated
explanation reflects what actually drove the prediction
\cite{jacovi2020towards,camburu2018esnli,deyoung2020eraser,
atanasova2023faithfulness,jain2019attention,wiegreffe2019attention,
lanham2023measuring,parcalabescu2023measuring}. Its consistent finding is that
plausible explanations and faithful explanations are not the same thing. A clear demonstration is by \citet{turpin2023language}. They insert biasing
features into the prompt, such as reordering options so the correct answer is
always the same letter. The bias systematically changes model predictions, yet
the chain-of-thought never mentions it. The explanations rationalize the biased
answer instead. Recent work begins to carry this question into audio. One
evaluates chain-of-thought faithfulness with both audio and reasoning
interventions \cite{mousavi2025investigating}. Another perturbs text tokens that
describe acoustic cues while the audio stays fixed \cite{tsangko2026acoustic}.
Neither
targets a specific prosodic cue with a matched resynthesis control, and
neither scores the stated cue of each utterance. We intervene on pitch and
energy with a matched pair and align the measured effect with the cue the
explanation claims.
\paragraph{Causal and counterfactual speech interventions.}
A counterfactual test changes one candidate cause and checks whether the
prediction changes \cite{ribeiro2016why,kaushik2020learning}. A canonical test for explanations is by \citet{atanasova2023faithfulness}. They edit
the input so that the prediction flips, and then test
whether the explanation reflects the words that caused the flip. Explanations
often fail this test. Within Audio-LLMs, recent work intervenes on model
internals instead, ablating or amplifying emotion-sensitive neurons to shift
predictions \cite{zhao2026neurons}. Internal interventions show where emotion
is encoded. They do not show which input evidence a model used, or whether its
explanation reports that evidence. We therefore intervene on the input signal.
Resynthesis can itself distort predictions, so we compare a prosody-preserving
resynthesis against a flattened one from the same pipeline, which controls for
vocoder artifacts. \citet{pastor2024explaining} perturb word-level segments and
paralinguistic features such as pitch and speaking rate to explain speech
classifiers post hoc, including on IEMOCAP. We instead test whether a model's
own natural-language rationale matches a matched-resynthesis intervention.
\section{Method}
\begin{figure*}[!t]
\centering
\includegraphics[width=\textwidth]{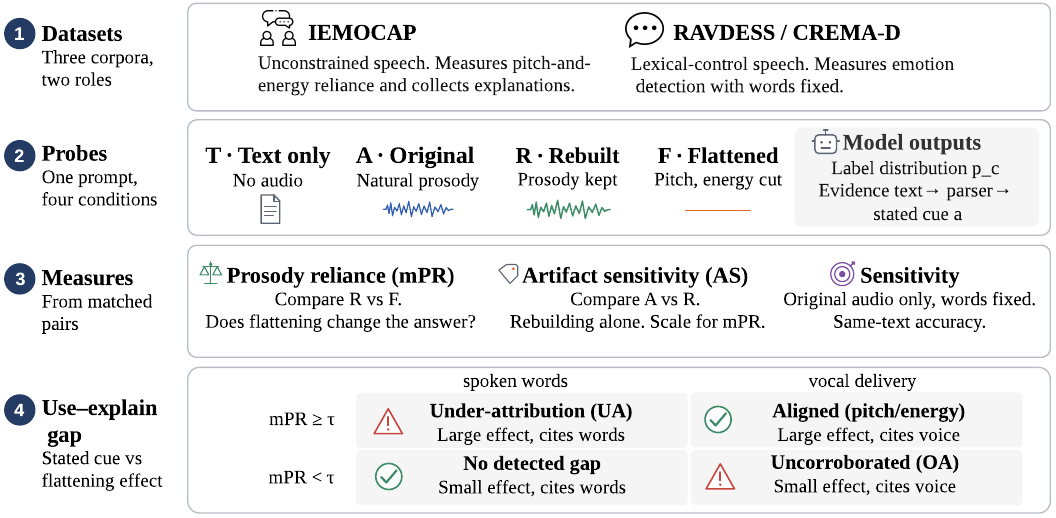}
\caption{Overview of the matched prosody audit on IEMOCAP
\cite{busso2008iemocap}, RAVDESS \cite{livingstone2018ravdess}, and CREMA-D
\cite{cao2014cremad}. Each utterance yields four conditions probed with an
identical prompt. Crossing the flattening effect against the stated cue separates
under-attribution (UA) from uncorroborated vocal citation (OA).}
\label{fig:framework}
\end{figure*}

Our audit asks one question. When a model cites prosody for its emotion answer,
did prosody actually drive that answer? Figure~\ref{fig:framework} shows the
four steps. First, we give two kinds of corpora two different roles. Second, we
probe every utterance under four matched conditions. Third, we compare matched
pairs of conditions and turn each comparison into a number. Fourth, we hold the
measured numbers against what the model's explanation claims.
\subsection{Datasets and Their Roles}
We use three corpora. IEMOCAP contains conversational speech with free wording
\cite{busso2008iemocap}. Words and prosody are both present, as in real speech.
We use IEMOCAP to measure prosody reliance and to collect explanations. RAVDESS
and CREMA-D contain fixed sentences spoken with different emotions
\cite{livingstone2018ravdess,cao2014cremad}. Sentence identity is balanced across
emotion labels, so lexical content is uninformative about emotion and accuracy
cannot be explained by words alone. We use these
two corpora to measure acoustic sensitivity. We additionally repeat the full
reliance audit, and Kimi-Audio's explanations, on CREMA-D. This repetition tests whether the reliance ordering
survives when the transcript is uninformative. All corpora are mapped to the
four emotions they share, namely angry, happy, sad, and neutral, and IEMOCAP
excited is merged into happy. Same-text accuracy is the accuracy within groups of one speaker's angry,
happy, and sad renditions of one sentence (chance $0.33$). Neutral stays in the four-way label
distribution used by every divergence measure. Reliance uses 150 utterances per
emotion, which is 600 utterances in total. Explanations use
a 200-utterance subset of the same speech, which is 50 per emotion, because
collecting and parsing free-form explanations requires additional processing.
Explanation-level estimates are therefore less precise than the
reliance estimates.
\subsection{Four Matched Conditions}
For each utterance we build four versions that share the same words
(Figure~\ref{fig:framework}). Condition $T$ gives the reference transcript as
text with no audio. It shows what the model predicts from words alone.
Condition $A$ is the original recording. Condition $R$ is a resynthesis that
keeps prosody. Condition $F$ is a resynthesis that flattens pitch and energy.
We build $R$ and $F$ with a WORLD-family vocoder \cite{morise2016world}. The
vocoder analyzes the recording into three parts. The first part is the
fundamental-frequency contour $f_0(t)$. This is the pitch of the voice at each
moment in time. The second part is the spectral envelope $S(t,f)$. It carries
the words and the speaker's timbre. The third part is the aperiodicity
$Ap(t,f)$. It carries breathiness. Condition $R$ re-renders the utterance from
these parts unchanged,
\begin{equation}
R = V(f_0, S, Ap),
\end{equation}
where $V$ is the synthesizer. So $R$ preserves the estimated prosodic
trajectories while adding the coloration of the vocoder itself. Condition $F$ applies the same synthesizer after
flattening,
\begin{equation}
F = N\!\left(V\!\left(\bar f_0, S, Ap\right)\right), \quad
\log \bar f_0 = \frac{1}{|T_v|}\sum_{t\in T_v} \log f_0(t),
\end{equation}
where the pitch contour is replaced by its geometric mean over the voiced
frames $T_v$ and $N$ renormalizes the frame energy toward a constant level at
the waveform stage. In our data this
removes essentially all pitch variation and most energy variation. Energy
flattening operates on the synthesized waveform. Frame RMS is renormalized
toward the utterance mean, gains are clamped between one third and three, and
near-silent frames keep their level. Timing and duration are not manipulated, and rhythm and
voice quality are intended to remain largely preserved. $F$ therefore removes expressive pitch and
energy rather than all of prosody. It also keeps spectral tilt and the
utterance's mean pitch, so every reliance value below is sensitivity to this
pitch-and-energy flattening and can miss reliance on the residual cues.
Both comparisons are matched. $R$ and $F$ pass through the same vocoder and
differ in the applied pitch-and-energy flattening. Their difference is the flattening effect. $A$ and $R$ carry the
same prosodic trajectories and differ in resynthesis. Their difference is the
artifact effect. Comparing $A$ directly against $F$ would mix these two
effects, because prosody and the vocoder change at once.
\subsection{Measures from Matched Pairs}
For each condition we read the model's scores for the four emotion labels and
turn them into a probability distribution,
\begin{equation}
p_c(e) = \frac{\exp \ell_c(e)}{\sum_{e'} \exp \ell_c(e')},
\end{equation}
where $c$ names the condition and $\ell_c(e)$ is the score for label $e$. The
hard prediction is the label with the highest probability. We write $p_T$,
$p_A$, $p_R$, and $p_F$ for the four distributions of one utterance.
We compare two distributions with the Jensen--Shannon divergence
\cite{lin1991divergence},
\begin{equation}
D(p, q) = \tfrac{1}{2}\mathrm{KL}(p \,\|\, m) + \tfrac{1}{2}\mathrm{KL}(q \,\|\, m),
\quad m = \tfrac{1}{2}(p + q),
\end{equation}
where $p$ and $q$ are the two distributions, $\mathrm{KL}$ is the
Kullback--Leibler divergence, and $m$ is their average. We compute it
with base-2 logarithms, so the value runs from zero for identical distributions
to one for disjoint ones. We use this divergence because it is symmetric, so neither condition is
treated as the reference, and bounded. All comparisons are within model, through the matched $R$--$F$ and $A$--$R$
contrasts.
Our central measure is matched prosody reliance,
\begin{equation}
\mathrm{mPR} = D(p_R, p_F).
\end{equation}
It is the shift in the answer distribution caused by flattening pitch and energy inside
the matched pipeline. We read such a shift as reliance only when it clearly exceeds
the model's own resynthesis scale.
We add two label-level counts. The flip rate is the fraction of utterances
whose top label changes between $R$ and $F$. The neutral-collapse rate is the
fraction of all utterances whose top label moves from a non-neutral prediction
under $R$ to neutral under $F$. The second count shows flattening draining emotion rather than swapping emotions.
Artifact sensitivity $\mathrm{AS}$ is the
divergence between $p_A$ and $p_R$. It measures how much resynthesis alone
changes the answer. We report the difference $\mathrm{mPR}-\mathrm{AS}$ as a descriptive margin
and, as shorthand, call it the artifact-adjusted reliance margin. The
adjustment is a reference comparison rather than a deconfounded causal
correction, because the $R$--$F$ and $A$--$R$ contrasts perturb the signal in different ways.
$F$ shares the resynthesis path of $R$, so $\mathrm{AS}$ gives the scale of shifts
that resynthesis alone produces. A negative margin only withholds a reliance
claim, and the explanation measures below use raw $\mathrm{mPR}$. The label scores are not post-hoc calibrated, so we read magnitudes within
model, and a temperature and divergence sensitivity analysis appears in the
supplementary material. The text-pull term
\begin{equation}
\mathrm{TR} = D(p_R, p_T) - D(p_F, p_T)
\end{equation}
is positive when flattening moves the answer toward the words-only
distribution. A positive value means the removed pitch and energy had been pulling the
model away from a purely lexical judgment.
\subsection{Use--Explain Gap}
\begin{table}[!tb]
\centering
\small
\setlength{\tabcolsep}{3pt}
\begin{tabular*}{\columnwidth}{@{\extracolsep{\fill}}l p{0.72\columnwidth}@{}}
\toprule
& Explanation \\
\midrule
$A$ (original) & ``The speaker uses a firm and possibly raised tone, which is typical of anger.'' \\
$R$ (rebuilt) & ``The speaker uses a firm and possibly raised tone, which is often associated with anger.'' \\
$F$ (flattened) & ``The speaker's tone and intonation convey anger.'' \\
\bottomrule
\end{tabular*}
\caption{Qwen2-Audio on one IEMOCAP utterance \cite{busso2008iemocap}
(transcript ``Just don't think like that.'', gold angry). The model answers
angry in all three conditions, and flattening barely moves its label
distribution ($\mathrm{mPR}=0.002$). Yet the explanation of $A$ credits the
voice, and the explanation of $F$ cites intonation for audio whose pitch is
constant.}
\label{tab:example}
\end{table}
Alongside each label the model gives an explanation (Table~\ref{tab:example}). A parser reads the
explanation and records the stated cue. The stated cue is vocal delivery,
spoken words, both, or no stated cue. A rare other category (two of 200
validation items) is treated as no stated cue. Explanations citing both count
as vocal.
Explanations with no stated cue trigger neither gap measure below. The gap
measures use the explanation produced for the original recording $A$. The
per-condition citation rates in Results use each condition's own explanation.
Faithfulness is the relation between what the model uses and what it says.
Throughout, use means counterfactual reliance under our pitch-and-energy
intervention.
With $\tau=0.05$ as a shared operating point, not a model-calibrated boundary,
we check two mismatches per utterance,
\begin{equation}
\mathrm{UA} = \mathbf{1}\!\left[\, \mathrm{mPR} \ge \tau \ \wedge\ a =
\text{spoken words} \,\right],
\end{equation}
\begin{equation}
\mathrm{OA} = \mathbf{1}\!\left[\, \mathrm{mPR} < \tau \ \wedge\ a =
\text{vocal delivery} \,\right],
\end{equation}
where $a$ is the stated cue and $\mathbf{1}$ marks whether the condition
holds. Under-attribution UA fires when flattening moved the answer but the
explanation credits the words. OA marks a vocal citation not
corroborated by the tested intervention. It fires when flattening did not move the answer but
the explanation credits the voice, and it is not proof that the voice went
unused. Averaging each indicator over the 200 utterances gives a
model's UA and OA rates. A single threshold cannot equal every model's artifact
level, so these rates are secondary summaries (a model-specific threshold is in
the supplementary), and our primary evidence is the threshold-free association
between stated cue and measured reliance.
\section{Experimental Setup}
\paragraph{Models.}
We evaluate a range of open Audio-LLMs spanning different audio encoders,
language backbones, training recipes, and scales ($5.6$B--$13$B parameters), namely Qwen2.5-Omni
\cite{xu2025qwen25omni}, Qwen2-Audio \cite{chu2024qwen2audio}, Kimi-Audio
\cite{kimiteam2025kimiaudio}, WavLLM \cite{hu2024wavllm}, Phi-4-Multimodal
\cite{microsoft2025phi4mini}, and SALMONN \cite{tang2023salmonn}. 
\paragraph{Prompting and parsing.}
Each model receives the same prompt in every condition and decodes greedily.
The prompt asks for the emotion, its evidence, and an evidence type (a tag marking the evidence as spoken
words, vocal delivery, or both). For the label distribution we read the
model's scored probabilities over the four emotion labels.  For each label we pool the first-position logits of its case and
leading-space surface forms with a log-sum-exp, and a surface form that spans
several tokens is approximated by its first token. The supplementary material
gives the full procedure. For the stated cue we read the explanation text. We do not use the
model's own evidence type, because the tag frequently contradicts the text it
accompanies. The parser also flags explanations that
merely echo the transcript. Echoed explanations still count as spoken words and
carry the echo flag. On a held-out sample of 102 explanations disjoint from
parser development, it reaches Cohen's $\kappa$ of 0.79, with F1 of 0.92 on the
vocal-versus-not distinction that drives OA and 0.92 on the words
distinction that drives under-attribution. On the 200-item development sample
that informed the parser, agreement is 0.93 with $\kappa$ of 0.91.
\paragraph{Stability screening.}
Closed-set probing can react to prompt format rather than to audio. Text LLMs
are known to be sensitive to option order and prompt formatting
\cite{pezeshkpour2024large,sclar2024quantifying}. We therefore validate the
probe itself before interpreting any reliance value. For each model we permute
the order of the four labels in the prompt and measure the agreement of its
predictions across orders.  A model counts as label-order stable when its agreement
reaches 0.60 between the default order and its reversal. Over all $24$ orders
of the four labels on RAVDESS, at least $86\%$ of each stable model's
predictions match the default order, and averaging over a Latin square of four orders
gives the same split (supplementary). A model must also separate emotions above
chance on RAVDESS (same-text accuracy at least $0.40$), and a model that meets
both criteria is eligible for reliance claims (eligibility table in the
supplementary). The accuracy criterion changes no decision for the six
main-audit models.
Reliance values from stable models support counterfactual effect claims.
Reliance values from unstable models are reported as descriptive stress tests.

\paragraph{Statistical reporting.}
Our primary inference is the 95\% bootstrap confidence interval for the mean
per-utterance margin. A two-sided paired Wilcoxon signed-rank test on
per-utterance $\mathrm{mPR}$ against $\mathrm{AS}$ serves as a distributional
check that avoids assuming normality. Mean and rank statistics can disagree in
sign for right-skewed values, and we flag such cases as descriptive. Margins
and intervals use unrounded values, so displayed differences can differ in the
last digit. Per-model tests are uncorrected for
multiple comparisons, and the headline contrast survives any standard
correction.
\section{Results}
We report results in the order of the audit. Probe stability comes first.
Acoustic sensitivity, prosody reliance, replication, and explanation
attribution follow. Table~\ref{tab:main} consolidates all levels.
\begin{table*}[!t]
\centering
\begin{tabular}{l c cc r@{\,}l r@{\,}l cc}
\toprule
& & \multicolumn{2}{c}{Sensitivity} & \multicolumn{4}{c}{Reliance $\Delta=\mathrm{mPR}-\mathrm{AS}$ [95\% CI]} & \multicolumn{2}{c}{Attribution} \\
\cmidrule(lr){3-4}\cmidrule(lr){5-8}\cmidrule(lr){9-10}
Model & Stab & RAV & CRE & \multicolumn{2}{c}{IEMOCAP} & \multicolumn{2}{c}{CREMA-D} & UA & OA \\
\midrule
Qwen2-Audio  & 0.88 & 0.92 & 0.77 & $-$.005 & [$-$.015,\,.004] & $-$.099 & [$-$.117,\,$-$.081] & 0.04 & 0.47 \\
Qwen2.5-Omni & 0.92 & 0.78 & 0.72 & $-$.010 & [$-$.020,\,.000] & $-$.089 & [$-$.101,\,$-$.077] & 0.10 & 0.32 \\
Kimi-Audio   & 0.89 & 0.67 & 0.43 & $+$.110 & [.088,\,.131] & $+$.088 & [.062,\,.115] & 0.28 & 0.02 \\
Phi-4$^\dagger$ & 0.28 & 0.35 & 0.33 & $+$.011 & [.003,\,.018] & $-$.013 & [$-$.020,\,$-$.006] & 0.10 & 0.34 \\
WavLLM$^\dagger$ & 0.57 & 0.33 & 0.27 & $+$.014 & [$-$.008,\,.036] & $+$.030 & [.014,\,.047] & 0.09 & 0.42 \\
SALMONN$^\ddagger$ & 0.00 & 0.33 & 0.33 & \multicolumn{2}{c}{--} & \multicolumn{2}{c}{--} & -- & -- \\
\bottomrule
\end{tabular}
\caption{Consolidated audit across six Audio-LLMs and three corpora,
IEMOCAP \cite{busso2008iemocap}, RAVDESS \cite{livingstone2018ravdess}, and
CREMA-D \cite{cao2014cremad}.
Sensitivity: same-text accuracy over the three non-neutral classes, from 96
groups on RAVDESS (24 actors, 288 utterances) and 1087 on CREMA-D (91 actors,
3261 utterances).
Reliance $\Delta=\mathrm{mPR}-\mathrm{AS}$ is the descriptive difference
between the flattening-effect scale and the resynthesis-artifact scale
($95\%$ CI). Attribution:
under-attribution (UA) and uncorroborated vocal citation (OA). Stab: label-order agreement.}
\label{tab:main}
\end{table*}
\paragraph{Probe stability.}
Reversing the prompt's label order leaves Qwen2-Audio, Qwen2.5-Omni, and
Kimi-Audio largely unchanged (agreement $0.88$ to $0.92$). SALMONN collapses entirely
(agreement $0.00$, echoing the first label). Phi-4 reaches $0.28$ and WavLLM
reaches $0.57$. The observed agreements are bimodal. They sit at or above $0.88$ for the first
three models and at or below $0.57$ for the rest, so the $0.60$ screening
boundary is not doing the work. Order invariance concerns the closed-set label
distribution, so it qualifies the reliance values of Phi-4 and WavLLM but not
their free-form explanations. We make counterfactual effect claims only for
the three stable models. Values from the other models are reported
descriptively and marked in Table~\ref{tab:main}.
\paragraph{Acoustic sensitivity.}
On RAVDESS the stable models reach same-text accuracy of $0.92$ (Qwen2-Audio),
$0.78$ (Qwen2.5-Omni), and $0.67$ (Kimi-Audio). On CREMA-D they reach $0.77$,
$0.72$, and $0.43$. Phi-4, WavLLM, and SALMONN stay at or below $0.35$ on both
corpora.
\paragraph{Prosody reliance and artifact control.}
On IEMOCAP ($600$ utterances, $150$ per emotion), Kimi-Audio's reliance exceeds
its artifact level ($\mathrm{mPR}$ $0.174$ vs. $\mathrm{AS}$ $0.064$). The
margin is $+0.110$ with $95\%$ CI $[0.088, 0.131]$ and paired Wilcoxon
$p<10^{-15}$. Speaker- and session-clustered bootstraps give $[.079, .146]$
and $[.095, .129]$, and the margin is positive for all ten speakers
(supplementary). Qwen2.5-Omni shows no significant difference ($p=0.91$) and its
margin is $-0.010$ with CI $[-0.020, 0.000]$. Qwen2-Audio's margin is $-0.005$
with CI $[-0.015, 0.004]$. The ordering does not depend on the artifact
reference. Raw $\mathrm{mPR}$ alone is $0.174$ for Kimi-Audio against $0.046$
and $0.059$ for the Qwen models. The text-pull term TR is positive only for
Kimi-Audio ($+0.063$, CI $[0.041, 0.084]$, $p<10^{-13}$) and negative for every
other model. About half of Kimi-Audio's top-label flips between $R$ and $F$ land on neutral,
most often on angry and happy (neutral-collapse rates $0.17$ and $0.23$), the emotions
where its $\mathrm{mPR}$ is highest ($0.24$ and $0.21$ versus $0.12$ on sad and
neutral; per-emotion values in the supplementary). Of Kimi-Audio's
$R$--$F$ flips, $48\%$ land on its text-only answer, which is mostly neutral,
against $32\%$ of $A$--$R$ flips. In probability terms, flattening shifts Kimi-Audio toward neutral ($+0.091$)
more than toward its text-only answer ($+0.049$; supplementary). Phi-4 and WavLLM
post small nominal margins on IEMOCAP ($+0.011$ and $+0.014$) and are read
descriptively. One caution belongs with this result. Kimi-Audio's technical
report lists IEMOCAP in its fine-tuning data \cite{kimiteam2025kimiaudio}, so
memorization cannot be ruled out on that corpus. CREMA-D is not listed.
\begin{figure}[!tb]
\centering
\includegraphics[width=\columnwidth]{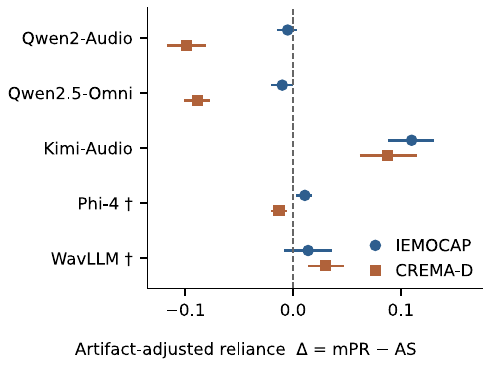}
\caption{Artifact-adjusted reliance margin
$\Delta$ on IEMOCAP \cite{busso2008iemocap} (circles) and CREMA-D \cite{cao2014cremad} (squares)
with $95\%$ CIs. The dashed line marks $\Delta=0$, where mean $\mathrm{mPR}$ equals mean $\mathrm{AS}$. $^\dagger$label-order unstable.}
\label{fig:scatter}
\end{figure}
\paragraph{Replication on CREMA-D.}
Figure~\ref{fig:scatter} plots the artifact-adjusted margin
$\Delta=\mathrm{mPR}-\mathrm{AS}$ on both corpora for each model. On CREMA-D,
Kimi-Audio again separates from its artifact level ($\mathrm{mPR}$ $0.21$ vs.
$\mathrm{AS}$ $0.12$, $p<10^{-11}$), with a margin of $+0.088$ and CI
$[0.062, 0.115]$. Both Qwen margins are negative on CREMA-D ($-0.099$ and
$-0.089$). Of the six models, only Kimi-Audio is reliably positive on both
corpora. Scoring each label by its full token sequence keeps every IEMOCAP
margin sign (Kimi-Audio $+0.092$), and on CREMA-D the flattening flip rate minus the resynthesis flip rate
(top-label changes) has the sign of every margin (supplementary).
\begin{table}[!tb]
\centering
\setlength{\tabcolsep}{1pt}
\begin{tabular*}{\columnwidth}{@{\extracolsep{\fill}}lccc@{}}
\toprule
Model & Pitch only & Energy only & Joint \\
\midrule
Kimi-Audio   & .128[.09,.17] & .063[.04,.09] & .178[.13,.23] \\
Qwen2-Audio  & .019[.01,.03] & .030[.02,.04] & .047[.04,.06] \\
Qwen2.5-Omni & .028[.02,.04] & .026[.02,.03] & .064[.05,.08] \\
\bottomrule
\end{tabular*}
\caption{Flattening-component ablation on IEMOCAP \cite{busso2008iemocap}
($N{=}120$, balanced). Mean divergence from $R$ with $95\%$ bootstrap CIs.}
\label{tab:ablation}
\end{table}
\begingroup
\renewcommand{\thefootnote}{\fnsymbol{footnote}}%
\footnotetext[2]{Label-order unstable (agreement $<0.60$): reliance
estimates, and the UA/OA that combine with them, are descriptive, not primary
causal evidence.}%
\footnotetext[3]{Probe-failure case: downstream reliance and attribution
results are not reported because of complete label-order failure.}%
\endgroup
\paragraph{Flattening components.}
A pitch-only flattening $F_p$ and an energy-only flattening $F_e$, from the
same WORLD decomposition, decompose the joint effect
(Table~\ref{tab:ablation}). Kimi-Audio's pitch-only effect ($.128$) is roughly twice
its energy-only effect ($.063$). The paired difference is $+.065$ with $95\%$
CI $[.026, .106]$ and Wilcoxon $p<10^{-3}$. The pitch-only effect alone exceeds
Kimi-Audio's artifact scale, and the pitch and energy components are approximately additive.
Neither single component moves either Qwen model above its artifact scale
($.019$ to $.030$). The joint condition agrees closely with the main-audit estimates
($.178$/$.047$/$.064$ versus $.174$/$.046$/$.059$).
\begin{table}[!tb]
\centering
\small
\setlength{\tabcolsep}{2pt}
\begin{tabular*}{\columnwidth}{@{\extracolsep{\fill}}l ccc cc cc@{}}
\toprule
& \multicolumn{3}{c}{Vocal-cite} & \multicolumn{2}{c}{$\mathrm{mPR}$} & \multicolumn{2}{c}{cue--mPR} \\
\cmidrule(lr){2-4}\cmidrule(lr){5-6}\cmidrule(lr){7-8}
Model & $A$ & $R$ & $F$ & wrd & voc & $n_{\mathrm{v}}/n_{\mathrm{w}}$ & $r$ \\
\midrule
Qwen2.5-Omni & .47 \,[.40,.53] & .61 & .69 & .04 & .07 & 93/72 & $+$.12 \\
Qwen2-Audio  & .63 \,[.56,.69] & .73 & .81 & .03 & .05 & 125/39 & $-$.02 \\
Kimi-Audio   & .03 \,[.01,.06] & .05 & .03 & .15 & .12 & 6/109 & $-$.03 \\
Phi-4        & .55 \,[.48,.62] & .52 & .63 & .07 & .07 & 110/65 & $-$.01 \\
WavLLM       & .75 \,[.68,.80] & .77 & .71 & .12 & .10 & 149/37 & $-$.06 \\
\bottomrule
\end{tabular*}
\caption{Explanation dynamics on IEMOCAP \cite{busso2008iemocap} ($200$ utterances). Vocal-cite ($A$/$R$/$F$)
is the vocal-citation rate per condition. mPR is split by stated cue, with
vocal/words counts ($n_{\mathrm{v}}/n_{\mathrm{w}}$). Explanations with no stated cue ($35$/$36$/$85$ for
Omni/Qwen2-Audio/Kimi-Audio) are excluded from the split. $r$ is the
point-biserial correlation between citing vocal delivery and $\mathrm{mPR}$
over all $200$ utterances. Brackets give Wilson $95\%$ CIs.}
\label{tab:flow}
\end{table}
\paragraph{Explanation attribution.}
Table~\ref{tab:flow} reports stated cues on the explanation subset ($200$
utterances in total, $50$ per emotion). Qwen2-Audio cites vocal delivery on
$63\%$ of original recordings, $73\%$ of prosody-preserving resyntheses, and
$81\%$ of flattened ones. Phi-4's vocal-citation rate also rises after
flattening ($0.55$ to $0.63$).  Kimi-Audio cites vocal delivery on $3$ to $5\%$
of utterances across conditions. The gap rates follow. Kimi-Audio's UA is
$0.28$ and its OA is $0.02$. Qwen2-Audio's OA is $0.47$ and Qwen2.5-Omni's is
$0.32$, with UA of $0.04$ and $0.10$ (Wilson $95\%$ CIs: Kimi-Audio UA
$[.22,.34]$, OA $[.01,.04]$; Qwen2-Audio OA $[.40,.54]$, UA $[.02,.07]$;
Qwen2.5-Omni OA $[.26,.39]$, UA $[.06,.14]$). WavLLM's OA is $0.42$ and is read
descriptively. Of the Kimi-Audio explanations we score as words, $89\%$ echo
the transcript. Across models, citing vocal delivery and $\mathrm{mPR}$ never
correlate beyond $|r|=0.12$, and Kimi-Audio's $6$ vocal citations are too few
to read its $r$ inferentially. On 600 CREMA-D utterances, not listed in Kimi-Audio's
disclosed fine-tuning data, it cites vocal delivery on $0.2\%$ of explanations
and on none of the 272 with $\mathrm{mPR}\ge\tau$ (supplementary).
\paragraph{Cue-specific analysis.}
To separate claims the intervention can test, a coding rule validated against
two blind coders ($\kappa\ge0.85$) sorts vocal explanations into explicit pitch
or loudness claims, generic ones (``tone''), and claims about cues $F$ keeps.
None of Qwen2-Audio's $125$ vocal explanations cites only timing or voice
quality. Its $40$ explicit claims fall below $\tau$ in $33$ cases and its $85$
generic ones in $61$. Explicit claims fall below $\tau$ at least as often as
all its vocal explanations ($94/125$) for every $\tau$ from $0.025$ to $0.10$.
Because $F$ keeps mean pitch and loudness, a variant of $F$ also sets both to
the speaker's neutral level, and Qwen2-Audio's $32$ claims of raised pitch or loudness
still fall below $\tau$ at least as often ($25/32$ versus $91/124$ over $199$ resynthesizable utterances;
supplementary). Qwen2.5-Omni makes only three
such raised claims.
On flattened audio Qwen2-Audio still cites intonation or pitch movement in $11$
of $200$ explanations and never mentions flatness. Taking the stated cue from
the explanation of $R$, which shares $F$'s resynthesis path, raises OA to $0.565$ (Qwen2-Audio) and $0.400$ (Qwen2.5-Omni), and
full-label scoring keeps OA at $0.48$ and $0.32$. A paraphrased prompt raises
vocal citation (Kimi-Audio $6$ to $9$, Qwen2-Audio $125$ to $170$ of $200$)
but keeps the ordering.
\paragraph{Extension to newer models.}
We also audited five 2025--26 Audio-LLMs with the same protocol. Three are eligible, namely DeSTA2.5 \cite{lu2025desta25}, the only eligible non-Qwen
backbone, Qwen3-Omni \cite{xu2025qwen3omni}, and the explanation-trained
EmotionThinker \cite{wang2026emotionthinker}. All three have positive IEMOCAP
margins ($+0.06$ to $+0.16$), but none exceeds its artifact scale on CREMA-D,
and EmotionThinker's training data include IEMOCAP, so we make no reliance
claim for them. Their vocal citation shows no significant link to measured
reliance ($r=0.01$, $0.13$, and $0.03$), and EmotionThinker cites
intonation or pitch movement in $37$ of $200$ explanations of flattened audio
(supplementary).
\section{Discussion}
\paragraph{Three findings.}
In the audited models, hearing emotional delivery, responding to flattening,
and reporting it come apart. First, hearing does not imply using.
Among the stable models, ranking by same-text accuracy differs from ranking by
artifact-adjusted reliance. Second, using does not imply saying. The one model
that relies on pitch and energy rarely reports it, and its words-based
explanations mostly echo the transcript. A missing account is not evidence of
missing perception, since the model may register delivery without verbalizing
it, so we read under-attribution as a failure to report. Third, saying does not
imply using. The other stable models cite vocal delivery where flattening
barely moves the answer, even more often after flattening, so wording alone
does not show which explanations the intervention corroborates.
\paragraph{Methodological implications.}
Label order and resynthesis each change the results. If $A$ is compared with $F$ directly and label order is ignored, all five main-audit models run on CREMA-D (all but SALMONN) read as
relying on pitch and energy. The artifact scale leaves two of the five, and the stability screen leaves one (supplementary).
\paragraph{Scope and generalization.}
The protocol is model-agnostic and needs only label scores and an
explanation. The
dissociation is an existence proof, not a model ranking to generalize.
The three stable models share Qwen-family language backbones. Models with
LLaMA-2, Vicuna, and Phi backbones were in the pool
\cite{hu2024wavllm,tang2023salmonn,microsoft2025phi4mini} but failed the
stability screen, so the restriction is an outcome of screening. The non-Qwen DeSTA2.5 passes the screen, and its vocal citation likewise shows no significant link
to measured reliance.
The audio pathways of the stable three differ sharply
\cite{chu2024qwen2audio,xu2025qwen25omni,kimiteam2025kimiaudio}, but so does training, so the pattern cannot be attributed to the audio pathway.
\paragraph{Next steps.}
An explanation can cite a cue whose removal barely changes the answer, so cited
cues should be tested by removing them. Prompts and training should ask for specific cues (pitch, loudness, rate, voice quality) rather than
``tone'', since a prompt asking for the specific cue raises Qwen2-Audio's
explicit pitch or loudness claims from $40$ to $63$ of $200$ yet $51$ of $63$ stay below $\tau$ (supplementary).
Training can reward stated cues that predict the effect of their removal.
Interventions on timing and voice quality, with model-side measures of input
atypicality, should extend the audit, and each should report a resynthesis
baseline and a label-order check.
\paragraph{Limitations.}
Our claims concern sensitivity to one pitch-and-energy intervention. The audit
can miss reliance on timing, rhythm, or voice quality, and a low reliance value
shows low counterfactual sensitivity rather than unused cues, since redundant
cues can leave the answer unchanged. For Kimi-Audio the effect grows with
intervention strength (supplementary). Flattening can also move the input off the natural
distribution. Across three blind listeners, $F$ was judged flatter than $R$ in $117$ of
$120$ judgments, nearly as intelligible ($4.3$ versus $4.6$ of $5$), and less natural ($2.66$
versus $4.97$ of $5$). An energy-flat control with another clip's same-emotion pitch contour,
rated about as unnatural as $F$, moves Kimi-Audio less than $F$ (by $0.045$,
CI $[0.015, 0.074]$; the borrowed contour still carries emotional movement, so
this is likely a lower bound). If oddness alone drove the shift, the control and $F$ would match, so this challenges an oddness-only account without ruling
out all flattening-specific shift. Four labels limit the emotion range.
With six CREMA-D labels (adding disgust and fear) Kimi-Audio's margin stays
positive ($+0.044$), and with a five-level arousal rating it stays well above the
Qwen models ($+0.069$ versus $+0.013$ and $-0.007$), but explanation findings stay
four-label. Model coverage is small, and
citation rates change under a paraphrased prompt even though the ordering
holds. The UA and OA rates use IEMOCAP, which Kimi-Audio has seen, though the
dissociation replicates on CREMA-D. First-token scoring shifts absolute
label distributions, so comparisons stay within model, and the parser assigns
one cue per explanation.
\section{Conclusion}
Whether an Audio-LLM hears emotional delivery, responds when pitch and energy
are flattened, and says so are separate questions, and in the audited models
the answers come apart. Kimi-Audio responds to flattening yet rarely cites
the voice, while the Qwen models cite vocal delivery where flattening barely
changes the answer, a pattern that a resynthesis baseline and a label-order
screen make visible. The mismatches we report are with sensitivity to one pitch-and-energy
intervention, not unfaithfulness to prosody in general. An explanation's stated
cue should be tested by removing that cue, with a resynthesis baseline and a
label-order check reported.
\section*{Acknowledgments}
This work was supported by the National Research Foundation of Korea (NRF)
under Grant No.\ RS-2023-00273751 funded by the Korean government.

\bibliography{aaai2027}

\clearpage


\section*{Supplementary material}

# Supplementary Document
# Auditing Prosodic Faithfulness in Audio-LLM Speech Emotion Explanations


**Hyunjung Byun, Gun Il Kim, Beakcheol Jang**

Graduate School of Information, Yonsei University, Seoul, Republic of Korea
hjbyun25@yonsei.ac.kr, kim_gunil_94@yonsei.ac.kr, bjang@yonsei.ac.kr


This document supports claims made in the main paper. Sections follow the order of the paper. Parser validation and stability diagnostics validate the two measurement instruments. Reliance statistics, the CREMA-D replication, and the per-emotion attribution tables expand the Results. Threshold robustness expands the sensitivity analyses. The flattening-component ablation appears in the main paper. All analyses are reproducible from the accompanying code, with a fixed seed and a bootstrap of $B$=10,000 resamples. UA denotes under-attribution and OA a vocal citation not corroborated by the tested intervention (main paper, Method). Reliance uses 600 utterances (150 per emotion) and the use–explain gap uses 200 utterances.

## S1. Measurement Validation

**Parser.** Supports: “On the 200-item development sample that informed the parser, agreement is 0.93 with $\kappa$ of 0.91.” Cue-type attribution is the one measurement in this paper that depends on interpreting text rather than on model scores, so we validate it directly. All 200 explanations in the parser-validation sample were annotated by a single human rater blind to the parser’s output, following a written guide. The human labels were collected before the final text-first parser was written, and they informed the decision to replace the tag-based parser. The agreement figures below are therefore development-set agreement on the sample that motivated the parser, not held-out validation. The taxonomy adds a rare `other` category for explanations that fit none of the four cues. It covers two of the 200 items. Like `no evidence` it triggers neither gap measure, and both stay in the 200-utterance denominator over which the UA and OA rates are averaged. We use `no evidence` and no stated cue interchangeably for the same category.

**What the disagreements look like.** Of the 200 items, the parser agrees with the human label on 186. The sample is a blind random draw of 200 explanation instances, 40 per model across the five explanation-producing models. The 14 disagreements are almost all of one benign kind. The most common is an explanation that paraphrases the content of the utterance without naming any cue. An example is “The speaker is discussing grief, which is typically associated with sadness”. A human reads this as an implicit appeal to the words while the text-first parser, finding no explicit lexical or vocal cue, records no evidence. This boundary sits between `words` and `no evidence`. It leaves untouched the vocal-versus-not distinction that drives OA, and it can only remove utterances from under-attribution, because a `words` explanation read as `no evidence` stops counting toward UA. Measured UA is therefore, if anything, an undercount. The two binary indicators reach F1 of 0.985 (vocal versus not) and 0.931 (words versus not). We saw no case where the parser labeled a purely lexical explanation as vocal.

| Category | P | R | F1 | $n$ (human) |
| --- | --- | --- | --- | --- |
| vocal | 0.964 | 1.000 | 0.982 | 54 |
| words | 0.968 | 0.897 | 0.931 | 68 |
| both | 0.953 | 0.932 | 0.943 | 44 |
| no evidence | 0.806 | 0.906 | 0.853 | 32 |
| other | 0.500 | 0.500 | 0.500 | 2 |

Table 1: Per-category parser performance against blind human annotation.

### S1.1 Why the parser is text-first

Supports: “For the stated cue we read the explanation text. We do not use the model’s own evidence type, because the tag frequently contradicts the text it accompanies.”

At the final operating point the parser reaches category accuracy 0.930, Cohen’s $\kappa$ of 0.906, and cites-vocal precision and recall of 0.980 and 0.990. Our first parser trusted the `evidence_type` tag each model emits alongside its explanation. Human validation showed that tag to be unreliable, with category agreement of 0.465, $\kappa = 0.312$, cites-vocal F1 $= 0.775$. Models routinely tag an explanation `spoken_words` while the accompanying text describes tone, and Kimi-Audio’s tags are near-uninformative because most of its explanations echo the transcript rather than assert a cue at all. We also applied the frozen parser to a held-out sample of 102 explanations drawn from utterances disjoint from the 200-item development sample. A single rater annotated them under the same written guide, blind to parser output. The parser reaches category accuracy 0.863 and Cohen’s $\kappa$ of 0.794. The two binary distinctions that drive the

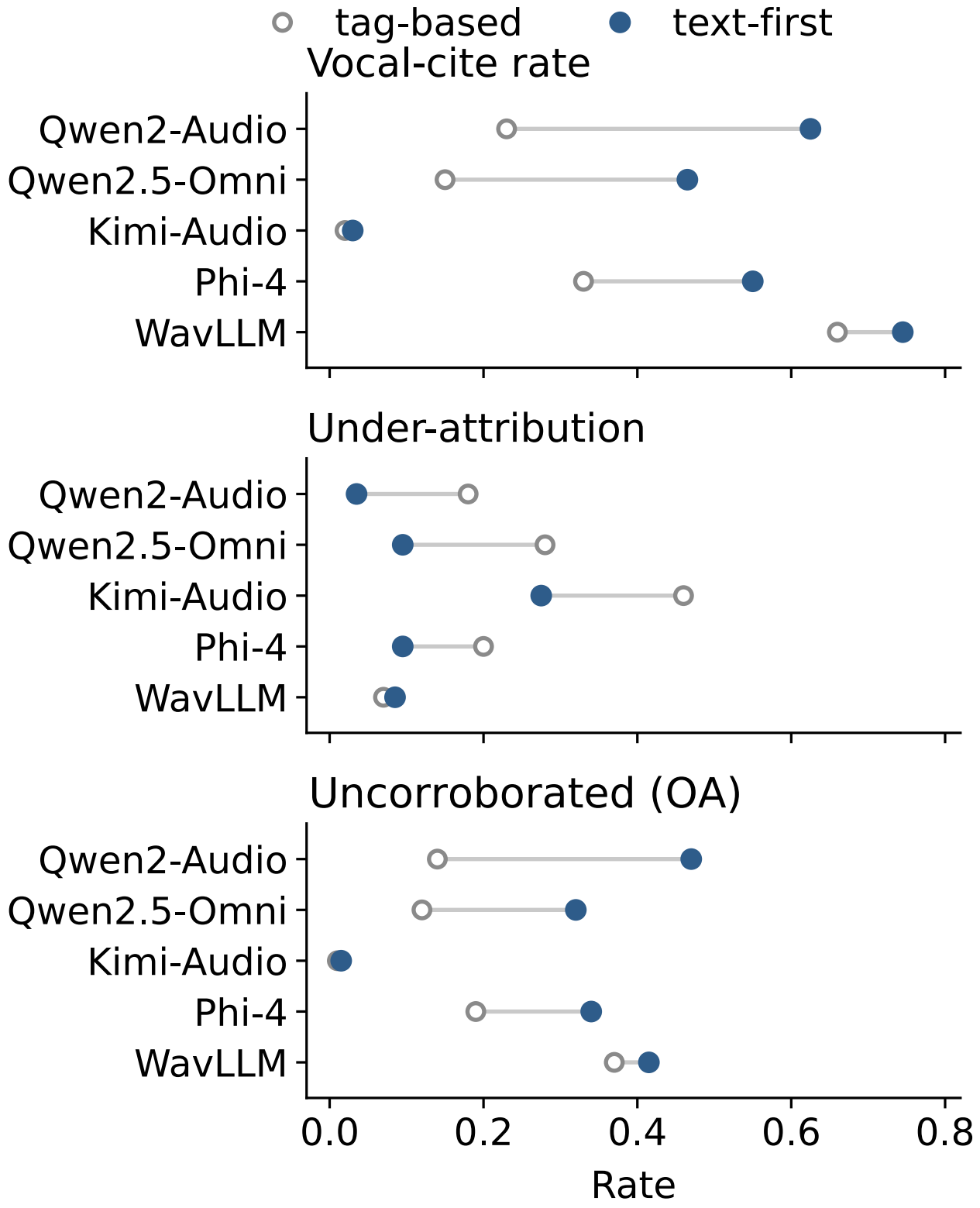


Figure 1: Effect of parser choice on vocal-citation, under-attribution, and OA rates. Gray denotes the tag-based parser and color denotes the validated text-first parser.

| Parser | Agreement | $\kappa$ | Cites-vocal F1 |
|---|---|---|---|
| Tag-based | 0.465 | 0.312 | 0.775 |
| Text-first (final) | 0.930 | 0.906 | 0.985 |

Table 2: Parser ablation. Agreement with blind human annotation ($N{=}200$) for the tag-based parser and the final text-first parser.

gap measures are more accurate than the five-way assignment. Citing vocal delivery reaches precision $1.00$ and recall $0.857$ (F1 $0.923$), and citing words reaches precision $0.952$ and recall $0.882$ (F1 $0.916$). The weakest category is no stated cue (F1 $0.703$), where the parser over-assigns by nine items. Those items are excluded from the per-cue means, so this error direction makes UA and OA conservative rather than inflated. The final parser ignores the tag and classifies the evidence text, additionally flagging transcript echo. This raises agreement from $\kappa = 0.31$ to $\kappa = 0.91$. The tag-based parser understated OA across the board (Figure 1). We report this because it bears on how such measurements should be made. An attribution metric inherits the errors of whatever reads the explanation, and that reader needs validating too.

| Model | words ($n$) | parroted ($n$) | Share |
|---|---|---|---|
| Kimi-Audio | 109 | 97 | 89% |
| Qwen2.5-Omni | 72 | 35 | 49% |
| Qwen2-Audio | 39 | 12 | 31% |
| Phi-4 | 65 | 20 | 31% |
| WavLLM | 37 | 0 | 0% |

Table 3: Share of `words` explanations that echo the transcript.

| Model | Agr | LS Acc | Reading |
|---|---|---|---|
| Qwen2.5-Omni | 0.92 | – | audio-grounded |
| Kimi-Audio | 0.89 | – | audio-grounded |
| Qwen2-Audio | 0.88 | – | audio-grounded |
| WavLLM | 0.57 | 0.242 | only angry survives |
| Phi-4 | 0.28 | 0.217 | below chance |
| SALMONN | 0.00 | $\sim$0.34 | not recoverable |

Table 4: Stability diagnostics. Agr is prediction agreement across label orders. LS Acc is accuracy over the three affective classes (angry, happy, and sad) after Latin-square averaging over four label orders, shown for the unstable models. A balanced-gold majority baseline is $0.33$ and uniform four-label chance is $0.25$.

## S1.2 Transcript parroting

Supports: “Of the Kimi-Audio explanations we score as words, $89\%$ echo the transcript.”

The parrot flag lives inside the `words` category rather than beside it. An explanation that repeats the transcript is scored `words` and additionally flagged, so the taxonomy of the main paper is unchanged. Because a parroted explanation asserts no cue, it is worth asking how much under-attribution survives when echoes are removed. Per-emotion counts bound the parrot-free rate without rescoring. For Kimi-Audio the UA rate of $0.275$ falls to at most $0.060$, so at least $78\%$ of its under-attribution is transcript echo rather than an explicit lexical claim. The bounds for the other models are $[0.020, 0.095]$ for Qwen2.5-Omni, $[0.040, 0.095]$ for Phi-4, $[0.015, 0.035]$ for Qwen2-Audio, and $0.085$ exactly for WavLLM, which produces no echoes. The reading of Kimi-Audio therefore changes. It is not that the model credits the words. It is that the model asserts almost no evidence at all, since $182$ of its $200$ explanations are either transcript echoes or no-cue statements.

## S1.3 Stability

Supports: “averaging over a Latin square of four orders gives the same split.” Order invariance concerns the closed-set label distribution, so it qualifies mPR for Phi-4 and WavLLM but not their free-form explanations, which are produced in a separate channel and are not scored against an offered label list. This is why the main paper reports their attribution behavior while treating their reliance estimates as stress tests.

### S1.4 A Llama-3.1 model below the accuracy criterion

We also ran the screen and the reliance audit on Ultravox v0.5 (Fixie.ai 2025) (`fixie-ai/ultravox-v0_5-llama-3_1-8b`; Llama-3.1-8B-Instruct with a Whisper-large-v3-turbo encoder), with the identical prompt, reorder protocol, and resynthesis code. Its label-order agreement is $0.694$, above the $0.60$ boundary, but its chance-corrected agreement is only $\kappa = 0.03$ because it answers neutral on most clips (110 of 160), and its same-text accuracy is $0.108$. It is therefore below the eligibility criterion (S5.1) and is not audited in the main paper. For completeness, its margins are small, $+0.011$ $[0.003, 0.020]$ on IEMOCAP and $+0.022$ $[0.012, 0.033]$ on CREMA-D, against $+0.110$ and $+0.088$ for Kimi-Audio, and its text-pull term is negative on both corpora, unlike Kimi-Audio's. Flattening reduced its within-utterance $f_0$ standard deviation to $0.00$ Hz on both corpora. The eligible non-Qwen model is DeSTA2.5 (S5.9).

### S1.5 Scoring protocol

Each model is queried with its native chat template and greedy decoding. For the label distribution we read the logits at the first answer position. Each label contributes the token ids of its surface forms, including case and leading-space variants. Ids shared between labels are dropped, so the four scores never draw on the same evidence. Where a surface form spans more than one token, only its first token enters the pool, which is an approximation of the full sequence probability and a limitation of the probe. The number of retained ids can therefore differ across labels, so the four scores are not guaranteed to draw on equally many surface forms. The per-label score is the logsumexp over the retained ids, and equation (3) of the main paper normalizes the four scores. No length normalization is involved because scoring uses a single position. Audio is resampled to each model's native rate. Resynthesis uses pyworld with default analysis settings (dio with stonemask refinement, cheaptrick, d4c). IEMOCAP excited is merged into happy. Exact checkpoints and the four label orders ship with the code release.

**Robustness of the scoring approximation.** Every divergence in this paper is computed from four label scores, so it is worth asking whether the separation between models survives a statistic that does not use the label distribution at all. The flip rate counts utterances whose top label changes between two conditions, and it depends only on which label wins. We compare the flattening flip rate with the resynthesis flip rate on CREMA-D. The difference is $+.105$ for Kimi-Audio, $+.053$ for WavLLM, $-.078$ for Phi-4, $-.122$ for Qwen2.5-Omni, and $-.158$ for Qwen2-Audio. This ordering and every sign match the ordering and the signs of the artifact-adjusted margin in main-paper Table 2. Kimi-Audio behaves the same way on IEMOCAP, where the difference is $+.168$. The separation of Kimi-Audio from the Qwen models therefore does not rest on the first-token approximation.

## S2. Reliance Statistics and Replication

Supports: the T/A/R/F audit underlying every reliance measure, and “Of the six models, only Kimi-Audio is reliably positive on both corpora.”

Table 5 shows the audit at the level of raw conditions, before it is reduced to the summary measures in the main paper. The T/A/R/F accuracies give an intuitive, condition-level view. The $A \to R$ drop tracks the resynthesis artifact and the $R \to F$ drop tracks the prosody effect. $\mathrm{AS}$ and $\mathrm{mPR}$ themselves, however, are not these accuracy differences. They are Jensen–Shannon divergences between the full label distributions (Method). The accuracy columns are shown only as a readable proxy. The pattern is nonetheless visible in both. Kimi-Audio loses $15$ points of accuracy from $R$ to $F$ while its $A \to R$ drop is small, matching a large $\mathrm{mPR}$ over a small $\mathrm{AS}$. Qwen2-Audio shows the opposite. Most of its degradation is already present at $R$, i.e. resynthesis rather than flattening. The neutral-collapse column shows how prosody removal acts. For Kimi-Audio $15\%$ of all utterances flip specifically to neutral under flattening, the signature of expressive speech losing its affect rather than swapping one emotion for another.

| | Accuracy | | | | | | $R \to F$ | |
|---|---|---|---|---|---|---|---|---|
| Model | $T$ | $A$ | $R$ | $F$ | AS | mPR | flip | neu |
| Qwen2-Audio | .45 | .54 | .42 | .34 | .051 | .046 | .16 | .02 |
| Qwen2.5-Omni | .50 | .73 | .60 | .49 | .069 | .059 | .26 | .07 |
| Kimi-Audio | .56 | .80 | .75 | .60 | .064 | .174 | .29 | .15 |
| Phi-4 | .52 | .45 | .44 | .41 | .044 | .055 | .33 | .07 |
| WavLLM | .47 | .87 | .72 | .64 | .120 | .134 | .22 | .10 |
| SALMONN | .43 | .26 | .25 | .25 | .010 | .013 | .00 | .00 |

Table 5: Audit in raw form on IEMOCAP (Busso et al. 2008) (150 utterances per emotion). Accuracy per condition, mPR, AS, and flip rates.

Supports: “The margin is $+0.110$ with $95\%$ CI $[0.088, 0.131]$ and paired Wilcoxon $p < 10^{-15}$.” and “Qwen2.5-Omni shows no significant difference ($p = 0.91$).” Among the three label-order-stable models, Kimi-Audio is the only one whose margin over the artifact baseline has a CI excluding zero ($+.110$ $[.088, .131]$), and of the six models it is the only one reliably positive on both corpora. Clustered bootstraps agree. Resampling the ten IEMOCAP speakers gives $[.079, .146]$ and resampling the five sessions gives $[.095, .129]$. The per-speaker margin is positive for every one of the ten speakers, ranging from $+.04$ to $+.25$. *Temperature and divergence sensitivity.* The stored per-utterance distributions allow offline rescaling, since softmax at temperature $\theta$ equals normalizing $p^{1/\theta}$. Temperature is applied to the four aggregated

| Model | mPR [95% CI] | AS [95% CI] | $p$ |
|---|---|---|---|
| Qwen2-Audio | .046[.040,.052] | .051[.043,.059] | .027 |
| Qwen2.5-Omni | .059[.052,.065] | .069[.061,.076] | .91 |
| Kimi-Audio | .174[.154,.194] | .064[.053,.076] | $< 10^{-15}$ |
| Phi-4$^\dagger$ | .055[.049,.061] | .044[.040,.049] | .034 |
| WavLLM$^\dagger$ | .134[.117,.151] | .120[.103,.137] | .027 |
| SALMONN$^\ddagger$ | .013[.012,.015] | .010[.009,.011] | (floor) |

Table 6: Reliance against the artifact baseline. $^\dagger$label-order unstable; $^\ddagger$probe-failure case.

label scores rather than to the underlying surface-form token logits, so this is a label-score sensitivity analysis and not model calibration. Rescaling changes the absolute magnitudes, as expected for uncalibrated scores, but not the separation. Kimi-Audio's IEMOCAP margin is $+.136$, $+.110$, and $+.066$ at $\theta{=}0.5$, $1$, and $2$, each with a bootstrap CI excluding zero, and its CREMA-D margin behaves the same way ($+.096$, $+.088$, $+.055$). Replacing the divergence with Hellinger distance gives margins of $+.135$ and $+.101$ on the two corpora. Qwen2.5-Omni's CREMA-D margin stays negative under every setting. Kimi-Audio's positive margin is therefore preserved across the tested label-score temperatures and under Hellinger distance. Absolute magnitudes do depend on temperature, which is why the main paper reads them only within model. This is a sensitivity analysis rather than a calibration, since no temperature is fit to validation data. Qwen2.5-Omni's point estimate is negative ($-.010$ $[-.020, .000]$) and its test is non-significant, which is why the main text reads the Qwen reliance estimates conservatively rather than claiming a small effect. One nuance is worth stating. Qwen2-Audio's mean mPR falls below its mean AS, yet the rank-based Wilcoxon is weakly significant in the other direction ($p = .027$). The AS distribution has a right tail that pulls the mean up. On medians the two are close. Neither reading supports a reliance claim, and the main table reports the mean-based comparison.

**Text-pull (TR).** Supports: “The text-pull term TR is positive only for Kimi-Audio ($+0.063$, CI $[0.041, 0.084]$, $p < 10^{-13}$) and negative for every other model.”
$\mathrm{TR} = D(p_R, p_T) - D(p_F, p_T)$. A positive value means flattening prosody moves the prediction toward the text-only distribution.

**What the controls change.** Both controls change which models an audit would call prosody-reliant. Without the resynthesis control, the naive $A$–$F$ divergence on CREMA-D is $0.283$ for Qwen2-Audio, $0.209$ for Kimi-Audio, $0.183$ for Qwen2.5-Omni, $0.134$ for WavLLM, and $0.084$ for Phi-4, so all five would read as showing a substantial flattening effect. The artifact-adjusted margin leaves two of them positive, and it moves Qwen2-Audio from first place to last, since its apparent effect sits below its own resynthesis scale. The label-order screen then removes WavLLM, whose agreement is $0.57$. One model survives both controls. Reporting $A$–$F$ alone would therefore have manufactured four apparent cases of prosody reliance.

**Per-emotion margins.** The aggregate margin averages over emotions whose margins differ in sign. For Qwen2-Audio the angry margin is $+0.021$ with CI $[0.013, 0.030]$ while the sad margin is $-0.049$ $[-0.090, -0.010]$. For Qwen2.5-Omni the happy margin is $+0.052$ $[0.018, 0.088]$ while the sad margin is $-0.079$ $[-0.111, -0.046]$. A negative margin means the resynthesis artifact exceeds the flattening effect, so the probe cannot resolve reliance for that emotion rather than showing that none exists. Kimi-Audio is the only model whose margin is positive for every emotion, and three of its four per-emotion intervals exclude zero. We therefore read the aggregate margins as summaries rather than as uniform statements about every emotion.

**Attribution on a corpus outside the disclosed training data.** Kimi-Audio's technical report lists IEMOCAP but not CREMA-D. We therefore repeated the explanation analysis on $600$ CREMA-D utterances with the same generation recipe and the frozen parser. The reliance margin is $+0.088$, which matches main-paper Table 2, and prosody reliance is if anything stronger than on IEMOCAP, with mean $\mathrm{mPR}$ of $0.392$ for angry and $0.302$ for happy against an overall $0.210$. The model nonetheless cites vocal delivery on $0.2\%$ of utterances, against $3.0\%$ on the IEMOCAP explanation subset, and none of the $272$ utterances whose $\mathrm{mPR}$ reaches $\tau$ cite vocal delivery. The gap between measured reliance and stated cue therefore does not depend on the corpus appearing in the disclosed training data. We report the vocal-citation rate rather than the full category split here, because CREMA-D uses twelve fixed sentences and its explanations are almost entirely transcript echo.

**Explanation generation does not change the reliance estimate.** The reliance audit runs with explanation generation disabled, while the attribution analysis requires explanations. We therefore repeated the audit on $300$ IEMOCAP utterances, $75$ per emotion, with explanation generation enabled. The margins agree with main-paper Table 2. Kimi-Audio gives $+0.111$ with $95\%$ CI $[0.081, 0.143]$ against $+0.110$, and its margin is positive for all ten speakers in both runs. Qwen2-Audio gives $-0.008$ $[-0.022, 0.006]$ against $-0.005$, and Qwen2.5-Omni gives $-0.002$ $[-0.017, 0.012]$ against $-0.010$. Every interval overlaps its counterpart in main-paper Table 2. Kimi-Audio's text-pull term stays positive at $+0.076$ $[0.048, 0.106]$ against $+0.063$. Generating an explanation therefore does not shift the label distribution enough to change any reliance conclusion.

| Model | mPR [CI] | AS | $p$ | IEM. |
|---|---|---|---|---|
| Kimi-Audio | .210 [.185,.236] | .121 | $<10^{-11}$ | .174 |
| WavLLM[†] | .128 [.114,.142] | .098 | $<10^{-5}$ | .134 |
| Qwen2-Audio | .075 [.066,.084] | .174 | n.s. | .046 |
| Qwen2.5-Omni | .051 [.046,.056] | .140 | n.s. | .059 |
| Phi-4[†] | .055 [.051,.060] | .068 | n.s. | .055 |

Table 7: CREMA-D (Cao et al. 2014) reliance with $95\%$ CIs, beside the IEMOCAP (Busso et al. 2008) estimate.

| Model | Angry | Happy | Sad | Neutral |
|---|---|---|---|---|
| Qwen2-Audio | .036 | .103 | .110 | .052 |
| Qwen2.5-Omni | .049 | .068 | .034 | .053 |
| Kimi-Audio | .394 | .302 | .111 | .033 |
| Phi-4 | .053 | .056 | .059 | .052 |
| WavLLM | .169 | .147 | .123 | .073 |

Table 8: Per-emotion mPR on CREMA-D (Cao et al. 2014).

### S2.1 Decoupling of stated cue from measured reliance

Supports: “Across models, citing vocal delivery and $\mathrm{mPR}$ never correlate beyond $|r| = 0.12$.”

The $r$ column is computed over all 200 utterances, coding an explanation as $1$ if it cites vocal delivery (`vocal` or `both`) and $0$ otherwise (`words` or no stated cue). The per-cue mPR means use only the two stated-cue groups. For this correlation only, no-cue explanations are coded as $0$, and they are not reassigned to the words category. The absence of association should be read under this coding, and power is limited where vocal citations are rare.

**CREMA-D replication.** Supports: “Kimi-Audio again separates from its artifact level ($\mathrm{mPR}$ $0.21$ vs. $\mathrm{AS}$ $0.12$, $p < 10^{-11}$).”

Two further checks support this replication. A bootstrap that resamples the $90$ CREMA-D actors instead of utterances gives a margin CI of $[.064, .115]$, nearly identical to the utterance-level interval. At the signal level, flattening reduces the mean within-utterance $f_0$ standard deviation from $39.2$ Hz to $0.00$ Hz across the $600$ utterances. The mean frame-energy coefficient of variation falls from $1.09$ to $0.41$, and the IEMOCAP audit subset shows the same pattern ($1.14$ to $0.49$). Durations are preserved by construction. We repeated the full T/A/R/F audit on CREMA-D ($150$ utterances per emotion), where twelve fixed sentences make the transcript uninformative about emotion. Neither Qwen model shows a positive margin on a corpus with no lexical shortcut, although Qwen2-Audio’s raw $\mathrm{mPR}$ rises, which is the basis for the claim that their low reliance reflects the models rather than IEMOCAP’s informative transcripts. The high-arousal concentration for Kimi-Audio is if anything sharper on CREMA-D than on IEMOCAP (angry $0.39$ against neutral $0.03$). We report it here rather than in the main paper because it is a secondary observation on a single model.

| Emotion | mean mPR | UA | parrot / words ($n$) |
|---|---|---|---|
| angry | 0.247 | 0.26 | 0.85 (23/27) |
| happy | 0.220 | 0.36 | 0.96 (24/25) |
| sad | 0.110 | 0.32 | 0.85 (33/39) |
| neutral | 0.098 | 0.16 | 0.94 (17/18) |

Table 9: Kimi-Audio per-emotion gap rates ($50$ utterances per cell).

## S3. Explanation and Threshold Analyses

**Per-emotion attribution.** Per-emotion reliance (mPR) is in S5.11, and the main paper reports the use–explain gap only in aggregate. We provide the per-emotion breakdown here and treat it as descriptive, because each cell contains only $50$ utterances. Under-attribution does not vary monotonically with mean mPR. Angry has the highest mPR but not the highest UA, and sad has substantially lower mPR yet a comparable UA rate. This is consistent with transcript echo dominating Kimi-Audio’s `words` explanations. Between $85\%$ and $96\%$ of them repeat transcript content rather than identifying an alternative lexical cue. With only four emotion-level cells we do not interpret the differences or their correlations inferentially. Per-emotion UA does not vary monotonically with mPR, and its variation may reflect transcript echo as much as measured reliance. The mPR values above are computed on the $n{=}200$ explanation subset. They show the same high-arousal pattern of the larger $n{=}600$ label-probing set (Table 17), where reliance is also higher for angry and happy than for sad and neutral. mPR is computed from label distributions and is independent of the explanation parser.

### S3.1 Neutral-skewed OA is strongest in the Qwen models

Neutral OA is substantially elevated for the two Qwen models, smaller for Phi-4, and negligible for WavLLM, so we read this as a Qwen-dominant tendency rather than a universal cross-model pattern. Qwen2-Audio is the clearest case. It cites vocal delivery on $82\%$ of neutral utterances despite a mean mPR of $0.038$. The direction is consistent with the main-paper observation that vocal citations persist or increase after flattening. Vocal-language attribution can stay high where measured reliance on pitch and energy is weak. OA concentrates on neutral speech. For Qwen2-Audio the OA rate on neutral utterances is $0.66$ against $0.41$ on the other emotions. For Qwen2.5-Omni it is $0.52$ against $0.25$. Values for the unstable models are descriptive ($0.40$ against $0.32$ for Phi-4 and $0.42$ against $0.41$ for WavLLM).

**Threshold robustness.** Supports: “a model-specific threshold is in the supplementary.” The main paper uses $\tau = 0.05$ as a shared, descriptive threshold and treats the gap rates as secondary summaries (mean AS ranges .04–.12

| | $\tau{=}0.05$ | | $\mathrm{Q}_{95}(\mathrm{AS})$ | |
|---|---|---|---|---|
| Model | UA | OA | UA | OA |
| Qwen2-Audio | .035 | .470 | .000 | .595 |
| Qwen2.5-Omni | .095 | .320 | .010 | .430 |
| Kimi-Audio | .275 | .015 | .070 | .025 |
| Phi-4 | .095 | .340 | .025 | .500 |
| WavLLM | .085 | .415 | .010 | .735 |

Table 10: Gap rates under two threshold definitions.

| Model | $s{=}0.5$ | $s{=}1$ | Monotone |
|---|---|---|---|
| Kimi-Audio | .053[.03,.08] | .175[.14,.22] | .79 |
| Qwen2-Audio | .020[.01,.03] | .044[.03,.06] | .72 |
| Qwen2.5-Omni | .022[.02,.03] | .059[.05,.08] | .76 |

Table 11: Graded flattening on IEMOCAP (Busso et al. 2008) ($N = 120$). Mean Jensen–Shannon divergence from $R$ at half and full flattening strength $s = 1 - \alpha$ with $95\%$ bootstrap CIs, and the fraction of utterances whose divergence increases with strength.

across models, so no single $\tau$ can equal every model's artifact level). A per-model alternative (setting $\tau$ to the 95th percentile of that model's own AS distribution) changes the absolute rates, and finer orderings among the models with high OA shift with it. Under either definition the qualitative asymmetry is preserved. Kimi-Audio is the only one of the five explanation-producing models whose UA exceeds its OA, and every other model remains strongly OA-dominant. A per-model threshold is not comparable across models, since it rescales each model against its own noise, which is why the main paper uses a single shared $\tau$ and reads the rates descriptively.

## S4. Graded Intervention

Supports the intervention-scope discussion in Limitations. The main audit compares two settings, full prosody and full flattening. To test whether the measured effect tracks the amount of variation removed, we synthesize an intermediate condition from the same WORLD decomposition. A retention factor $\alpha$ scales the pitch contour in the log domain around its voiced-frame mean and scales the energy renormalization by the same factor. Setting $\alpha = 1$ leaves the utterance at $R$, and $\alpha = 0$ applies full flattening. Flattening strength is $s = 1 - \alpha$, so larger $s$ means a stronger intervention. We probe the three stable models at $\alpha = 0.5$ and $\alpha = 0$ on the ablation subset (30 utterances per emotion, $N = 120$, fixed seed) and report $\mathrm{mPR}_\alpha = D(p_R, p_{F_\alpha})$. Three points follow. First, the response is graded for every model. Half strength yields between $30\%$ and $45\%$ of the full effect, the paired differences are $+.123$, $+.024$, and $+.038$ with CIs excluding zero for all three models (Wilcoxon $p < 10^{-7}$), and the divergence increases with strength for $72\%$ to $79\%$ of individual utterances. A response confined to the extreme setting would have pointed to an off-manifold artifact. The graded response reduces, though does not eliminate, that concern, and it tracks the amount of pitch and energy variation removed. Second, the three renderings of the joint condition agree closely. On the same 120 utterances Kimi-Audio gives $.174$ under the main pipeline, $.178$ under the component ablation, and $.175$ here, a spread of $.004$. The flattened condition is regenerated in each experiment. Predictions for the resynthesis-preserving condition match exactly across runs while predictions for the flattened condition do not, so the small differences are consistent with regeneration of the flattened stimuli rather than with sampling or inference noise. We report this agreement as a sensitivity check on the conclusions and not as an exact reproduction. Third, the grading does not change which model separates from its artifact level. At half strength no model exceeds its own artifact scale, so the reliance claim continues to rest on the full intervention. For Kimi-Audio at half strength angry remains the largest effect ($.087$), while happy ($.049$) and sad ($.048$) are nearly tied and neutral is lowest ($.027$).

## S5. Additional Robustness and Coverage Analyses

This section reports the analyses that the final version of the main paper summarizes in a sentence each. All use the paper's utterances, prompts, resynthesis code, scoring, $\tau = 0.05$, and bootstrap settings unless stated.

### S5.1 Eligibility

Supports: “A model must also separate emotions above chance on RAVDESS (same-text accuracy at least $0.40$), and a model that meets both criteria is eligible for reliance claims.”

A model is audited for reliance when its label-order agreement between the default and the reversed order reaches $0.60$ and its same-text accuracy on RAVDESS reaches $0.40$. Table 12 lists both criteria, and Cohen's $\kappa$ between the two orders, for every model we probed. Agreement alone can be high for a model that gives nearly the same answer every time, and the accuracy criterion removes such cases. Requiring $\kappa \geq 0.40$ as well would change no decision. The six models analyzed in the main paper keep their status under this rule.

| Model | Backbone | Agree | $\kappa$ | Same-text | Eligible |
|---|---|---|---|---|---|
| Qwen2-Audio | Qwen | .881 | .842 | .967 | yes |
| Qwen2.5-Omni | Qwen | .919 | .891 | .825 | yes |
| Kimi-Audio | Qwen | .887 | .833 | .708 | yes |
| DeSTA2.5 | Llama-3.1 | .875 | .831 | .808 | yes |
| Qwen3-Omni | Qwen | .925 | .890 | .592 | yes |
| EmotionThinker | Qwen | .975 | .967 | .967 | yes |
| Ultravox v0.5 | Llama-3.1 | .694 | .028 | .108 | no (accuracy) |
| Gemma 4 E4B | Gemma | .819 | .610 | .117 | no (accuracy) |
| Voxtral Mini | Mistral | .412 | .000 | .275 | no (order) |
| WavLLM | LLaMA-2 | .569 | .200 | .333 | no (order) |
| Phi-4-MM | Phi | .275 | .061 | .342 | no (order) |
| SALMONN | Vicuna | .000 | .000 | .333 | no (order) |

Table 12: Eligibility on the RAVDESS screening subset (10 actors, 160 clips). Agree: top-label agreement between default and reversed label order. Same-text: accuracy over non-neutral clips that share speaker and sentence. Values differ slightly from the 24-actor accuracies of main-paper Table 2, which use all 288 non-neutral utterances. Phi-4, WavLLM, and SALMONN keep their descriptive role in the main paper. Newer models: DeSTA2.5 (Lu et al. 2026), Qwen3-Omni (Xu et al. 2025), EmotionThinker (Wang et al. 2026), Ultravox (Fixie.ai 2025), Gemma 4 (Gemma Team 2026), and Voxtral (Liu et al. 2025).

### S5.2 Label orders

Supports: “Over all $24$ orders of the four labels on RAVDESS, at least $86\%$ of each stable model's predictions match the default order.”

*RAVDESS, all $24$ orders.* Agreement with the default order is $0.917$ for Kimi-Audio (minimum $0.875$), $0.893$ for Qwen2-Audio ($0.863$), and $0.925$ for Qwen2.5-Omni ($0.881$). The first-listed label is chosen on $0.22$ to $0.30$ of clips (no position preference: $0.25$).

*IEMOCAP, eight orders.* On the $200$ explanation utterances, eight orders fixed in advance (two Latin squares), with the same $R$ and $F$ audio, give Kimi-Audio margins from $+0.080$ to $+0.118$, all with CIs above zero; its $\mathrm{mPR}$ is about seven

times the divergence the order change alone produces. The margins of Qwen2-Audio ($-0.002$ to $+0.034$) and Qwen2.5-Omni ($-0.037$ to $+0.024$) stay within their order-change divergence, so we do not read them as reliance. Qwen2-Audio's OA ranges from $0.335$ to $0.470$ across orders and its raised claims below $\tau$ from $17$ to $27$ of $32$. Citing the voice never correlates with $\mathrm{mPR}$ ($|r| \leq 0.14$, all $p > 0.05$).

## S5.3 Full-label scoring

Supports: “Scoring each label by its full token sequence keeps every IEMOCAP margin sign (Kimi-Audio $+0.092$).”

On the $200$ explanation utterances we rescored every label by the probability of its complete token sequence for each surface form, instead of its first token. Table 13 compares the two read-outs. Per-utterance $\mathrm{mPR}$ under the two read-outs correlates at Spearman $\rho \geq 0.996$ for all three models, and the re-run reproduces the stored first-token probabilities to within $1.3 \times 10^{-4}$, so the differences come from the read-out and not from the re-run. OA stays at $0.48$ for Qwen2-Audio and $0.315$ for Qwen2.5-Omni, and $27$ of Qwen2-Audio's $32$ raised pitch or loudness claims remain below $\tau$.

| Model | First token | Full label |
| --- | --- | --- |
| Kimi-Audio | $+.093\ [.057, .130]$ | $+.092\ [.056, .130]$ |
| Qwen2-Audio | $-.002\ [-.018, .015]$ | $-.002\ [-.019, .014]$ |
| Qwen2.5-Omni | $-.006\ [-.022, .011]$ | $-.006\ [-.022, .011]$ |

Table 13: Margin $\mathrm{mPR} - \mathrm{AS}$ with $95\%$ CI on the $200$ IEMOCAP explanation utterances under first-token and full-label scoring.

## S5.4 Six labels and an arousal rating

Supports: “With six CREMA-D labels (adding disgust and fear) Kimi-Audio's margin stays positive ($+0.044$), and with a five-level arousal rating it stays well above the Qwen models ($+0.069$ versus $+0.013$ and $-0.007$).”

*Six labels.* Adding disgust and fear ($150$ CREMA-D utterances each, $900$ in total) gives six-label screen agreement of $0.921$, $0.833$, and $0.658$ (Kimi-Audio, Qwen2-Audio, Qwen2.5-Omni; the last passes narrowly). Kimi-Audio's margin is $+0.044$ $[0.021, 0.069]$. It comes from the original four emotions ($+0.077$ $[0.048, 0.106]$), not from the two added ones ($-0.020$ $[-0.062, 0.022]$), which Kimi-Audio rarely recognizes. Both Qwen models stay below their artifact level ($-0.115$ and $-0.096$).

*Arousal rating.* Each model rated arousal on the $600$ IEMOCAP reliance utterances with five words (minimal, low, moderate, high, extreme), and the divergences use the five words. For Kimi-Audio, Qwen2-Audio, and Qwen2.5-Omni, ratings are stable under a reversed scale order ($\rho$ $0.96$, $0.75$, $0.97$) and track the human arousal annotation ($\rho$ $0.75$, $0.54$, $0.66$). Kimi-Audio's margin is $+0.069$ $[0.058, 0.081]$. Qwen2-Audio's is small but above zero ($+0.013$ $[0.009, 0.017]$, about a fifth of Kimi-Audio's), and Qwen2.5-Omni's is $-0.007$ $[-0.012, -0.002]$.

## S5.5 Cue coding

Supports: “None of Qwen2-Audio's $125$ vocal explanations cites only timing or voice quality.”

A rule fixed before human coding assigns each vocal explanation of $A$ one cue: explicit pitch or loudness, a cue flattening keeps (timing, rate, pauses, voice quality), or generic language such as “tone”; it also marks raised or intense pitch or loudness. Two blind coders coded $100$ vocal explanations ($25$ each from Qwen2-Audio, Qwen2.5-Omni, Phi-4, WavLLM). The rule agrees with each coder at $\kappa = 0.85$ and $0.91$ (five-way: pitch or loudness, pitch or loudness with a kept cue, kept cue only, generic, none) and $0.90$ and $0.94$ (raised claims); the coders agree with each other at $\kappa = 0.83$ (five-way).

Qwen2-Audio's $125$ vocal explanations split into $40$ explicit ($32$ raised), $85$ generic ($61$ below $\tau$), and none citing only kept cues. Explicit and raised claims fall below $\tau$ at least as often as all vocal explanations at every threshold (Table 14). Qwen2.5-Omni's $93$ split into $11$ explicit, $2$ kept-cue, and $80$ generic ($10$, $1$, $53$ below $\tau$); eight of the explicit ones say inflection is absent, which the intervention cannot contradict, and its three raised claims are all below $\tau$. Phi-4 and WavLLM are descriptive ($13/26$ and $13/18$ raised claims below $\tau$).

| $\tau$ | Explicit ($n$=40) | Raised ($n$=32) | All vocal ($n$=125) |
| --- | --- | --- | --- |
| 0.025 | .65 | .66 | .59 |
| 0.03 | .68 | .69 | .63 |
| 0.04 | .73 | .75 | .70 |
| 0.05 | .83 | .84 | .75 |
| 0.06 | .88 | .88 | .80 |
| 0.075 | .90 | .91 | .83 |
| 0.10 | .93 | .94 | .87 |

Table 14: Share of Qwen2-Audio's vocal explanations of $A$ whose utterance has $\mathrm{mPR} < \tau$, by cue. At $\tau = 0.05$ the counts are $33/40$, $27/32$, and $94/125$.

*Level claims.* $F$ keeps mean pitch and loudness, so raised claims are tested only in part. With pitch and loudness also set to the speaker's neutral level, Qwen2-Audio's raised claims fall below $\tau$ in $25$ of $32$ cases and its vocal explanations in $91$ of $124$ ($199$ utterances with a valid resynthesis).

*Absent pitch movement.* On $F$, whose pitch is constant, Qwen2-Audio cites intonation in $11$ of $200$ explanations (“The speaker's tone and intonation ...”) and never calls the voice flat.

*Pairing with $R$.* Using the explanation of $R$, which shares $F$'s resynthesis path, raises OA to $0.565$ (Qwen2-Audio) and $0.400$ (Qwen2.5-Omni); raised claims of $R$ fall below $\tau$ in $41$ of $47$.

## S5.6 Prompt variants

Supports: “A paraphrased prompt raises vocal citation (Kimi-Audio $6$ to $9$, Qwen2-Audio $125$ to $170$ of $200$) but keeps the ordering.”

We repeated the explanation run on the same $200$ utterances with a paraphrase of the prompt and with a prompt that asks

the model to name the specific cue. Table 15 reports vocal citation and OA on $A$. In all three prompts both Qwen models have higher OA than Kimi-Audio with non-overlapping intervals, and citing the voice is never positively and significantly correlated with $\mathrm{mPR}$. Single explanations change more than the aggregates. Whether an explanation cites the voice agrees with the original prompt on 0.72 to 0.96 of utterances, depending on model and prompt. With the cue-naming prompt Qwen2-Audio makes explicit pitch or loudness claims in 63 of 200 explanations (40 with the original prompt), and 51 of these 63 fall below $\tau$.

| Model | Original | Paraphrase | Cue-naming |
| --- | --- | --- | --- |
| Kimi-Audio | .03 / .015 | .045 / .020 | .06 / .040 |
| Qwen2-Audio | .63 / .470 | .85 / .635 | .76 / .555 |
| Qwen2.5-Omni | .47 / .320 | .43 / .315 | .37 / .240 |

Table 15: Vocal citation / OA on $A$ for three explanation prompts (200 IEMOCAP utterances).

## S5.7 Listening tests

Supports the description of $F$ in the Limitations. *Pairwise test.* Three blind listeners heard 40 $R$/$F$ pairs (10 per emotion, including the two pairs per emotion with the largest word-error increase) plus four catch pairs of identical clips, level-matched and in random order. They judged which clip is flatter in pitch and whether the speaker is the same, and rated intelligibility and naturalness (1–5). $F$ was heard as flatter in 117 of 120 judgments (0.97 $[0.93, 0.99]$), $R$ in none, and the speaker as the same in all 120; all catch pairs were judged identical. Intelligibility was 4.6 ($R$) and 4.3 ($F$), and naturalness 4.97 and 2.66.

*Control naturalness.* Three listeners rated single clips of $A$, $R$, $F$, and the control of S5.8 for 20 utterances. The control and $F$ received 1.18 and 1.07 (difference 0.11 $[-0.02, 0.28]$). The two tests use different presentations, so their absolute ratings are not comparable.

## S5.8 Control condition

Supports: “An energy-flat control with another clip’s same-emotion pitch contour, rated about as unnatural as $F$, moves Kimi-Audio less than $F$.”

The control $S$ comes from the same WORLD decomposition as $R$ and $F$. Its energy is flattened as in $F$, but its pitch contour is borrowed from another same-speaker, same-emotion utterance, stretched to the voiced duration and centered on the target’s mean pitch. $S$ and $F$ thus differ only in whether the pitch moves (pitch variation 3.96 semitones in $S$, 4.12 in $R$; energy coefficient of variation 0.49 in both $S$ and $F$). Over 199 utterances, Kimi-Audio moves less under $S$ than under $F$: $\mathrm{JSD}(R, F) - \mathrm{JSD}(R, S) = 0.045$ $[0.015, 0.074]$, likely a lower bound because the borrowed contour still carries emotional movement. For both Qwen models the difference is not detectable ($-0.002$ and $+0.002$).

## S5.9 Newer models

Supports the paragraph “Extension to newer models”. The five newer models are DeSTA2.5, Qwen3-Omni, EmotionThinker, Gemma 4, and Voxtral. Ultravox was screened separately (S1.4). Table 16 reports the eligible newer models with the protocol of the main paper. DeSTA2.5 (Lu et al. 2026) is the only eligible model with a non-Qwen language backbone. Qwen3-Omni (Xu et al. 2025) answers neutral on 91% of CREMA-D recordings (accuracy 0.335), so its CREMA-D margin carries little information. EmotionThinker (Wang et al. 2026) was trained with data that include IEMOCAP. Its explanations are much longer (median 1,248 characters against 143 for Qwen2.5-Omni), so we do not compare its citation rate with the other models. On $F$ it cites intonation or pitch movement in 37 of 200 explanations. Gemma 4 (Gemma Team 2026) and Voxtral (Liu et al. 2025) are not eligible (Table 12). For completeness, Gemma 4’s margin is $+0.053$ $[0.029, 0.077]$ on IEMOCAP and $-0.004$ $[-0.015, 0.007]$ on CREMA-D.

| Margin | DeSTA2.5 | Qwen3-Omni | EmotionThinker |
| --- | --- | --- | --- |
| IEMOCAP | $+.159$ | $+.079$ | $+.061$ |
| 95% CI | $[.140, .179]$ | $[.061, .097]$ | $[.041, .082]$ |
| CREMA-D | $-.026$ | $+.004$ | $-.105$ |
| 95% CI | $[-.053, .000]$ | $[-.005, .012]$ | $[-.126, -.084]$ |
| Vocal cite ($A$) | .54 | .92 | .995 |
| OA / UA | .15 / .23 | .53 / .02 | .40 / .00 |
| $r$ ($p$) | .01 (.89) | .13 (.07) | .03 (.85) |

Table 16: Newer models under the main protocol. $r$: cue–mPR correlation. Margins use the 600 reliance utterances per corpus, and explanation measures use the 200 IEMOCAP explanation utterances.

## S5.10 Direction of Kimi-Audio’s response

Supports: “Of Kimi-Audio’s $R$–$F$ flips, 48% land on its text-only answer, which is mostly neutral, against 32% of $A$–$R$ flips.”

Of Kimi-Audio’s 174 top-label changes from $R$ to $F$ on IEMOCAP, 84 (0.48) land on its text-only answer, and in 51 of these the text-only answer is itself neutral. For the 73 changes from $A$ to $R$ the share is 0.32. Measured as the change in probability from $R$ to $F$ minus the change from $A$ to $R$, Kimi-Audio moves toward neutral ($+0.091$ $[0.059, 0.124]$) and, to a smaller but reliable extent, toward its text-only answer ($+0.049$ $[0.013, 0.084]$). Flattening thus moves Kimi-Audio mainly toward neutral, the direction expected when emotional pitch is removed.

## S5.11 Per-emotion reliance

Supports: “the emotions where its $\mathrm{mPR}$ is highest”. Kimi-Audio is highest on angry and happy and lower on sad and neutral. Qwen2-Audio stays between 0.02 and 0.06 across emotions, and SALMONN stays at or below 0.02. The same high-arousal ordering appears on CREMA-D.

| Model | Angry | Happy | Sad | Neutral |
| --- | --- | --- | --- | --- |
| Qwen2-Audio | 0.02 | 0.06 | 0.06 | 0.04 |
| Qwen2.5-Omni | 0.04 | 0.10 | 0.05 | 0.05 |
| Kimi-Audio | 0.24 | 0.21 | 0.12 | 0.12 |
| Phi-4 | 0.06 | 0.07 | 0.04 | 0.06 |
| WavLLM | 0.13 | 0.15 | 0.15 | 0.11 |
| SALMONN | 0.01 | 0.02 | 0.01 | 0.01 |

Table 17: Per-emotion matched prosody reliance ($\mathrm{mPR}$) on IEMOCAP, 150 utterances per emotion.


\end{document}